\documentclass{article} 
\usepackage[T1]{fontenc}
\usepackage{iclr2026_conference,times}

\usepackage{amsmath,amsfonts,bm}

\def\eqref#1{equation~\ref{#1}}

\def\1{\bm{1}}

\DeclareMathAlphabet{\mathsfit}{\encodingdefault}{\sfdefault}{m}{sl}
\SetMathAlphabet{\mathsfit}{bold}{\encodingdefault}{\sfdefault}{bx}{n}

\usepackage{hyperref}
\usepackage{url}
\usepackage{amsmath,amssymb}
\usepackage{booktabs}
\usepackage{graphicx}
\usepackage{multirow}
\usepackage{xcolor}
\usepackage{enumitem}
\usepackage{wrapfig}
\usepackage{array}
\usepackage{colortbl}
\usepackage{pgfplots}
\usepackage{algorithm}
\usepackage{subcaption}
\usepackage{algpseudocode}
\usepackage{tikz}
\usetikzlibrary{arrows.meta}
\pgfplotsset{compat=1.18}

\setlist[itemize]{leftmargin=1.25em,itemsep=1pt,topsep=2pt}
\setlist[enumerate]{leftmargin=1.25em,itemsep=1pt,topsep=2pt}

\definecolor{pbblue}{HTML}{2C6E8F}
\definecolor{pborange}{HTML}{E8703A}
\definecolor{pbgreen}{HTML}{3A7D44}
\definecolor{pbup}{HTML}{C0392B}
\definecolor{pbgray}{HTML}{F1F3F5}
\definecolor{pbyellow}{HTML}{FFF2CC}
\definecolor{pbred}{HTML}{F4CCCC}
\definecolor{pbstrong}{HTML}{D9EAD3}

\newcommand{\strongcell}[1]{\cellcolor{pbstrong}{#1}}
\newcommand{\midcell}[1]{\cellcolor{pbyellow}{#1}}
\newcommand{\weakcell}[1]{\cellcolor{pbgray}{#1}}

\title{\textsc{PathBalance}: Diagnosing Path-Load\\Imbalance in Dense Language Models}

\author{Dushyant Singh Chauhan and Nils Lukas
\\
Computing and Mathematical Sciences Division \\
Mohamed bin Zayed University of Artificial Intelligence
\\
Abu Dhabi, United Arab Emirates
\\
\texttt{dushyant.chauhan@mbzuai.ac.ae}, \texttt{nils.lukas@mbzuai.ac.ae}
}

\newcommand{\loss}{\mathcal{L}}

\iclrfinalcopy 
\begin{document}

\maketitle

\begin{abstract}
Dense language models expose no explicit routing distribution, yet fine-tuning
can concentrate their internal computation in a small subset of attention heads,
MLP neurons, and residual-stream dimensions. We study this phenomenon as
\emph{path-load imbalance}, measuring activation strength ($A$), gradient
pressure ($G$), and activation-gradient attribution ($C$). On Intermediate
Algebra, after the best checkpoint, the top 2\% of MLP neurons increase their share
of attribution load from 15\% to 72\%, and the top 2\% of residual dimensions from
15\% to 36\%.
Higher residual-$C$ exposure predicts poorer retention of previously correct
answers, and suppressing train-hot MLP neurons reduces accuracy from 32.7\% to
1.5\%. Building on these findings, we introduce \textbf{\textsc{PathBalance}}, a
load-aware dropout method for full fine-tuning that measures the current load
before every update and masks the top-2\% hot units while the remaining network
is trained with cross-entropy. Across three math benchmarks and five
\texttt{Qwen3}/\texttt{Qwen3.5} models, \textsc{PathBalance} improves over SFT by
up to 16 percentage points on GSM8K and 50 on MATH, without changing the
inference architecture. Masking the same number of randomly chosen neurons yields
no gain, and a matched-epoch analysis shows that \textsc{PathBalance} shifts
attribution load from overloaded neurons to previously cold ones. The code is available \href{https://anonymous.4open.science/r/PathBalance/}{here}.
\end{abstract}

\begin{figure}[h!]
\centering
\includegraphics[width=\linewidth]{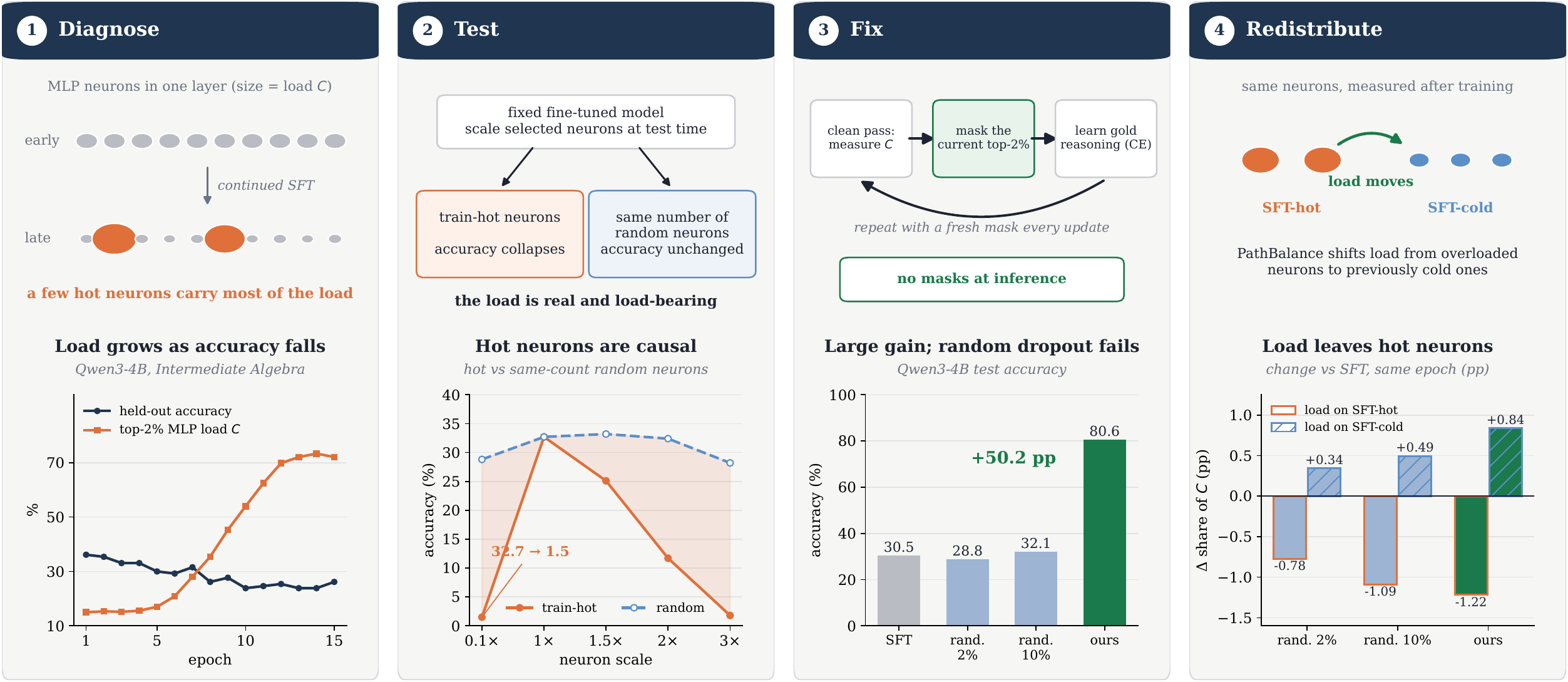}
\caption{\textsc{PathBalance} at a glance (\texttt{Qwen3-4B}). (1) Load concentrates on
a few MLP neurons as accuracy falls (Intermediate Algebra). (2) Scaling these neurons collapses accuracy;
random neurons do not. (3) Masking hot units during training gains 50 points;
random dropout does not. (4) Load moves from SFT-hot to SFT-cold neurons.
Targeting the few units that carry the load fixes the problem, and the model
learns to use previously cold units instead.}
\label{fig:teaser}
\end{figure}

\section{Introduction}
\label{sec:introduction}
Supervised fine-tuning (SFT) is the standard way to adapt a pretrained language
model to downstream tasks \citep{wei2022finetuned,ouyang2022training}, including
mathematical reasoning via worked solutions \citep{yu2024metamath}. On small datasets,
however, SFT is brittle: fine-tuning overwrites earlier abilities
\citep{kirkpatrick2017overcoming,luo2023empirical}, and in our
runs held-out accuracy peaks early, then declines as the model loses answers
it once got right (Section~\ref{sec:diag_forget}). Remedies such as early
stopping, weight decay, or dropout \citep{srivastava2014dropout} act on the
model as a whole; none asks \emph{where} in the network
the fine-tuning signal goes.

Sparse mixture-of-experts models make this question explicit: a router with an
auxiliary balancing loss keeps the computation from collapsing onto a few
overloaded experts \citep{shazeer2017moe,lepikhin2021gshard,fedus2022switch}.
Dense Transformers have no router, yet a few heads, feed-forward neurons, and
residual dimensions carry a disproportionate share of their function or magnitude
\citep{michel2019heads,dai2022knowledge,dettmers2022llmint8,sun2024massive}.
We therefore ask: \emph{does SFT concentrate the loss-relevant computation of a
dense model onto a few units, and does this concentration explain the loss of
held-out accuracy?}

We call this phenomenon \emph{path-load imbalance} and measure MLP neurons,
residual dimensions, and attention heads with $A$, $G$, and $C$, taking the
first-order attribution $C$ \citep{nanda2023attribution,kramar2024atpstar}
as a unit's load. Fine-tuning \texttt{Qwen3-4B} on two MATH subjects reveals four
regularities (Section~\ref{sec:problem}): (i)~on Intermediate Algebra, after the best checkpoint, the top
2\% of MLP neurons grow from 15\% to 72\% of the load and the top 2\% of residual
dimensions from 15\% to 36\%, while activations stay flat; (ii)~these hot units
are causally load-bearing, as scaling them collapses accuracy (MLP from 32.7\% to
1.5\%, residual to 0\%) far more than scaling random units; (iii)~high residual
load predicts forgetting (retention 30.4\% vs.\ 66.7\%); and (iv)~the harm comes
from \emph{newly} hot neurons, while neurons hot from the start are useful.

Hot units should therefore not be suppressed permanently; instead, the network
should not rely on whichever units are overloaded \emph{now}. \textsc{PathBalance}
is a load-aware dropout for full fine-tuning: before every update, an unmasked
pass measures the current $C$ of each unit, the top 2\% (12.5\% of heads) are masked, and the
remaining network is trained on the same data with ordinary cross-entropy (CE).
It adds no auxiliary loss or teacher and leaves inference unchanged. Across GSM8K
and two MATH subjects \citep{cobbe2021gsm8k,hendrycks2021measuring} and five
\texttt{Qwen3}/\texttt{Qwen3.5} models \citep{qwen2025qwen3,qwen2026qwen35}, it
improves over matched SFT in almost every setting, by up to 16 percentage points
on GSM8K and 50 on MATH, whereas masking the same number of random neurons, or
five times as many, gives no comparable gain. Our contributions are:
\begin{itemize}
\item \textbf{Diagnosis:} a component-resolved account of path-load imbalance,
showing that load concentrates, hot units are causally load-bearing, and late
concentration predicts forgetting (Section~\ref{sec:problem}).
\item \textbf{Method:} \textsc{PathBalance}, which re-measures load before every
update and masks the currently hot units, trained only with masked gold CE
(Section~\ref{sec:method}).
\item \textbf{Evidence:} gains across five models and three datasets, with
controls and an ablation showing that load-based selection drives the gains and
moves load onto cold neurons
(Sections~\ref{sec:training_results}--\ref{sec:why_sft}).
\end{itemize}

\section{Related Work}
\label{sec:related}
Interpretability research shows that Transformer computation is localized.
Individual attention heads specialize \citep{clark2019bert,voita2019heads} and many
can be pruned \citep{voita2019heads,michel2019heads}, feed-forward layers act as
key-value memories whose neurons store specific knowledge
\citep{geva2021ffn,dai2022knowledge}, small circuits implement specific
behaviors \citep{elhage2021framework,wang2023ioi}, and dictionary learning recovers
interpretable features \citep{bricken2023monosemanticity}.
Causal tracing, activation patching, and automated circuit discovery test which
components matter \citep{meng2022locating,zhang2023activationpatching,conmy2023acdc},
while gradient-based attribution \citep{sundararajan2017integrated} and first-order
attribution patching \citep{nanda2023attribution,kramar2024atpstar} give inexpensive estimates. Large
language models also develop a few outlier or massive activation dimensions that
dominate the residual stream \citep{dettmers2022llmint8,sun2024massive}. Our $C$
statistic belongs to this attribution family and is not an exact causal
decomposition.

Fine-tuning on a narrow task can overwrite previously acquired abilities, a form
of catastrophic forgetting \citep{kirkpatrick2017overcoming,luo2023empirical},
and neuron-level SFT updates only a selected subset of
neurons \citep{xu2025neft}. For mathematical reasoning, models are fine-tuned on
supplied or bootstrapped solutions to GSM8K and MATH problems
\citep{cobbe2021gsm8k,hendrycks2021measuring,yu2024metamath}, or distill
rationales from a teacher model \citep{hsieh2023distilling,shridhar2023distilling}.

Dropout discourages co-adaptation by removing random units during training
\citep{srivastava2014dropout}. Adaptive dropout learns input-dependent keep
probabilities \citep{ba2013adaptive}, and targeted dropout stochastically drops low-magnitude
weights or units so that the network tolerates later pruning \citep{gomez2019targeted}.
Closer to our work, guided dropout, excitation dropout, and RSC drop highly
important units or features of vision classifiers by learned strength, saliency, or gradient
\citep{keshari2019guided,zunino2021excitation,huang2020selfchallenging}.
Other methods reallocate underused capacity
\citep{qiao2019neural} or counter competition among predictive features
\citep{pezeshki2021gradient}.

Our work differs from these lines in three ways. First, instead of analyzing a
fixed trained model, we measure how fine-tuning redistributes loss-relevant load
over the units of a dense model, and show that the resulting hot units are
causally load-bearing and that their late concentration predicts held-out
forgetting. Second, unlike random, adaptive, or magnitude-based dropout, which remove random
or unimportant units, and like guided dropout, excitation dropout, and RSC,
\textsc{PathBalance} removes important units, but it ranks them by gold-loss attribution $C$ over the whole update window, re-measured
before every step, rather than by a learned strength or a per-example saliency or
gradient, and masks MLP neurons, residual dimensions, and heads of pretrained
language models during full fine-tuning. A same-size random control and the
redistribution analysis show that this selection rule, not dropout itself, drives
the gain and moves load onto previously cold units. Third, unlike mixture-of-experts balancing, it requires no
router, experts, or auxiliary loss, and unlike neuron-level
fine-tuning, it does not restrict which parameters are updated: all parameters
remain trainable, the mask only constrains which units may carry the loss at a
given step, and inference uses the unmodified model.

\section{Path-Load Imbalance}
\label{sec:problem}
We define load and show that it concentrates, is causally load-bearing, and predicts forgetting.

\subsection{Measuring Load: Activation, Gradient, and Attribution}
\label{sec:measurement}
Let $f_\theta$ be a dense decoder-only model and $(x,y)$ a prompt with its gold
solution. A unit $u$ in layer $\ell$ is an MLP channel (the input of the down
projection), a residual-stream coordinate, or a complete attention output-head
vector. For a scalar activation $a_{\ell u,t}$ at position $t$ and its gold-CE
gradient $g_{\ell u,t}=\partial\loss/\partial a_{\ell u,t}$, we define
\begin{equation}
 A_{\ell u}=\mathbb{E}_{t}|a_{\ell u,t}|,\qquad
 G_{\ell u}=\mathbb{E}_{t}|g_{\ell u,t}|,\qquad
 C_{\ell u}=\mathbb{E}_{t}|a_{\ell u,t}\,g_{\ell u,t}|.
 \label{eq:agc}
\end{equation}
For heads, $A$ and $G$ use $\ell_2$ norms and
$C_{\ell u}=\mathbb{E}_t|\langle a_{\ell u,t},g_{\ell u,t}\rangle|$, with the
absolute value taken after summing over the head's coordinates. The expectation
covers every gold-prediction position of the supplied reasoning and final answer;
prompt and padding positions are excluded.

The three channels answer different questions. \emph{Activation} $A$ asks which
units fire; it needs only a forward pass, but a strongly active unit may be
irrelevant to the loss. \emph{Gradient} $G$ asks where the loss applies
learning pressure; a unit can receive a large gradient while being nearly
inactive. \emph{Attribution} $C$ asks which units are both active and
loss-sensitive: $|a\,g|$ is the first-order estimate of how much the loss would
change if the unit's contribution were removed. $C$ is therefore our definition
of \emph{load}, while $A$ and $G$ tell us whether a change in load comes from
stronger firing or from stronger learning pressure. Appendix Table~\ref{tab:agc}
summarizes their roles, and Section~\ref{sec:diag_channel} shows empirically that
$C$ carries the clearest signal.

\label{sec:concentration}
To quantify concentration, for a channel $X\in\{A,G,C\}$ we normalize within each
layer and component,
\begin{equation}
 p_{\ell u}^{X}=\frac{X_{\ell u}}{\sum_v X_{\ell v}+\epsilon},\qquad
 \mathcal{S}_\ell^X=\operatorname{TopK}_u X_{\ell u},\qquad
 \mu_\ell^X=\sum_{u\in \mathcal{S}_\ell^X}p_{\ell u}^{X}.
 \label{eq:mass}
\end{equation}
The top-set mass $\mu$ is the share of a layer's load carried by its hot set $\mathcal{S}$;
under a uniform distribution the top 2\% of units would carry exactly 2\%. We
average $\mu$ with equal weight over layers so that large-magnitude layers do not
dominate. \emph{Training concentration} is the mass of the training distribution
on its own hot set; \emph{held-out exposure} is how much of a held-out example's
load falls on the training-defined hot set; and \emph{top-set overlap}
$|\mathcal{S}_{\rm train}\cap \mathcal{S}_x|/|\mathcal{S}_{\rm train}|$ compares the membership of two
independently ranked hot sets. We also report the effective number of units,
$N_{\rm eff}=\exp(-\sum_u p_u\log p_u)$.

\subsection{Diagnostic Setup}
\label{sec:diagnostics}
We fine-tune \texttt{Qwen3-4B} for 15 epochs on two MATH subjects
\citep{hendrycks2021measuring}, Precalculus and Intermediate Algebra, with full
fine-tuning, per-sample load logging, and a checkpoint after every epoch. For
attention we track the top 3 of 32 heads per layer; for MLP and residual units,
the top 2\% per layer (195 of 9728 MLP neurons). Unless stated otherwise, ``hot''
means the top units by training-set $C$ within a layer and checkpoint.
The held-out cohorts are validation-sized (Appendix Table~\ref{tab:setup}). Causal probes intervene only during generation and never modify the
checkpoint weights; each is compared with a same-count random control (full protocol in
Appendix~\ref{app:diagnostic_protocol}).

\subsection{Load Concentrates on a Few Units}
\label{sec:diag_load}
\label{sec:diag_channel}
Attribution is the most informative channel: across components, $C$ exposes the
structure that $A$ alone misses
(Appendix Table~\ref{tab:component_channel_heatmap}). Activation mass stays essentially
flat after the best checkpoint, whereas attribution and gradient mass grow,
most strongly in MLP and residual units. The remaining analyses therefore rank
units by $C$.

\label{sec:diag_concentration}
Load is already uneven at the best Intermediate Algebra checkpoint: the top 2\% of
MLP neurons carry 15\% of MLP $C$, over seven times their uniform share, and the top
2\% of residual dimensions carry 15\%. With continued training this grows to 72\% for
MLP and 36\% for residual units, while activation mass is unchanged; Precalculus
shows the same growth (Table~\ref{tab:diagnostics}a). Fine-tuning past the best
checkpoint thus funnels the loss-relevant computation through an increasingly
small set of units.

\begin{table}[t]
\caption{Diagnostic evidence (\texttt{Qwen3-4B}); (a), (c): Intermediate Algebra / Precalculus.
(a) Top-$k$ load mass (\%), best checkpoint $\rightarrow$ after full training (heads: top 3 of 32; MLP,
residual: top 2\%). (b) Generation-time scaling of train-hot vs.\ same-count random units, pooled over
both subjects (heads: Int.\ Alg.). (c) Retention (\%) of samples correct at epoch 1, by exposure
(colored: $p<0.05$ on Int.\ Alg.). \textcolor{pbup}{Red}: harmful or growing load; \textcolor{pbgreen}{green}: unchanged or beneficial.}
\label{tab:diagnostics}
\begin{center}
\small
\setlength{\tabcolsep}{5pt}
\scalebox{0.9}{%
\begin{tabular}{llccc}
\toprule
\multicolumn{5}{c}{\textbf{(a) Load concentrates after the best checkpoint}} \\
\midrule
\textbf{Channel} & & \textbf{Heads} & \textbf{MLP} & \textbf{Residual} \\
\midrule
$C$ & & 23 $\rightarrow$ \textcolor{pbup}{\textbf{26}} / 23 $\rightarrow$ \textcolor{pbup}{\textbf{29}} & 15 $\rightarrow$ \textcolor{pbup}{\textbf{72}} / 20 $\rightarrow$ \textcolor{pbup}{\textbf{68}} & 15 $\rightarrow$ \textcolor{pbup}{\textbf{36}} / 15 $\rightarrow$ \textcolor{pbup}{\textbf{55}} \\
$A$ & & 19 $\rightarrow$ \textcolor{pbgreen}{\textbf{18}} / 18 $\rightarrow$ \textcolor{pbgreen}{\textbf{18}} & 11 $\rightarrow$ \textcolor{pbgreen}{\textbf{11}} / 11 $\rightarrow$ \textcolor{pbgreen}{\textbf{11}} & 12 $\rightarrow$ \textcolor{pbgreen}{\textbf{10}} / 11 $\rightarrow$ \textcolor{pbgreen}{\textbf{10}} \\
$G$ & & 12 $\rightarrow$ \textcolor{pbgreen}{\textbf{12}} / 12 $\rightarrow$ \textcolor{pbgreen}{\textbf{12}} & 3 $\rightarrow$ \textcolor{pbup}{\textbf{12}} / 5 $\rightarrow$ \textcolor{pbup}{\textbf{13}} & 4 $\rightarrow$ \textcolor{pbup}{\textbf{18}} / 5 $\rightarrow$ \textcolor{pbup}{\textbf{20}} \\
\midrule
\multicolumn{5}{c}{\textbf{(b) Hot units are causally load-bearing}} \\
\midrule
\textbf{Component} & \textbf{Intervention} & \textbf{Baseline} & \textbf{Hot units} & \textbf{Random units} \\
\midrule
MLP & Suppress 0.1$\times$ & 134/410 = 32.7\% & \textcolor{pbup}{\textbf{6/410 = 1.5\%}} & \textcolor{pbgreen}{\textbf{118/410 = 28.8\%}} \\
MLP & Amplify 2.0$\times$ & 134/410 = 32.7\% & \textcolor{pbup}{\textbf{48/410 = 11.7\%}} & \textcolor{pbgreen}{\textbf{133/410 = 32.4\%}} \\
Residual & Suppress 0.1$\times$ & 134/410 = 32.7\% & \textcolor{pbup}{\textbf{0/410 = 0.0\%}} & \textcolor{pbgreen}{\textbf{95/410 = 23.2\%}} \\
Residual & Amplify 2.0$\times$ & 134/410 = 32.7\% & \textcolor{pbup}{\textbf{0/410 = 0.0\%}} & \textcolor{pbgreen}{\textbf{94/410 = 22.9\%}} \\
Heads & Suppress 0.1$\times$ & 39/84 = 46.4\% & \textcolor{pbup}{\textbf{7/84 = 8.3\%}} & \textcolor{pbgreen}{\textbf{27/84 = 32.1\%}} \\
Heads & Amplify 2.0$\times$ & 39/84 = 46.4\% & \textcolor{pbup}{\textbf{11/84 = 13.1\%}} & \textcolor{pbgreen}{\textbf{34/84 = 40.5\%}} \\
\midrule
\multicolumn{5}{c}{\textbf{(c) Residual load and head gradient predict forgetting}} \\
\midrule
\textbf{Channel} & \textbf{Component} & \textbf{High exposure} & \textbf{Low exposure} & \textbf{$p$} \\
\midrule
$C$ & Heads & 37.7 / 68.9 & 59.7 / 80.0 & 0.118 / 0.514 \\
$C$ & MLP & 50.7 / 75.6 & 47.2 / 73.3 & 0.836 / 0.999 \\
$C$ & Residual & \textcolor{pbup}{\textbf{30.4 / 55.6}} & \textcolor{pbgreen}{\textbf{66.7 / 93.3}} & 0.009 / 0.009 \\
$A$ & Heads & 50.7 / 66.7 & 47.2 / 82.2 & 0.833 / 0.353 \\
$A$ & MLP & 46.4 / 66.7 & 51.4 / 82.2 & 0.752 / 0.364 \\
$A$ & Residual & \textcolor{pbup}{\textbf{31.9 / 60.0}} & \textcolor{pbgreen}{\textbf{65.3 / 88.9}} & 0.017 / 0.059 \\
$G$ & Heads & \textcolor{pbup}{\textbf{26.1 / 62.2}} & \textcolor{pbgreen}{\textbf{70.8 / 86.7}} & 0.001 / 0.115 \\
$G$ & MLP & 39.1 / 62.2 & 58.3 / 86.7 & 0.174 / 0.114 \\
$G$ & Residual & \textcolor{pbup}{\textbf{34.8 / 62.2}} & \textcolor{pbgreen}{\textbf{62.5 / 86.7}} & 0.047 / 0.115 \\
\bottomrule
\end{tabular}}
\end{center}
\end{table}

\subsection{Hot Units Are Causally Load-Bearing}
\label{sec:diag_causal_group}
\label{sec:diag_causal}
To test whether the hot MLP neurons actually carry the computation, we scale the
train-hot MLP-$C$ neurons at the input of the down projection during generation
and compare with the same number of random non-hot neurons
(Table~\ref{tab:diagnostics}b). Suppressing the hot neurons collapses accuracy from
32.7\% to 1.5\%: 131 baseline-correct outputs become wrong and only 3 become
correct, whereas the random control stays at 28.8\%. Amplifying them also hurts
(11.7\%), and the harm grows smoothly with the amplification scale while the
random control stays flat (Figure~\ref{fig:teaser}, panel~2; the 3.0$\times$ point
uses 280 of the 410 pairs). The hot set is both
necessary and fragile: removing it breaks the model, and pushing more signal
through it breaks it as well.

\label{sec:diag_residual}
The same test on the residual stream scales the train-hot residual-$C$
dimensions (51 of 2560 per layer) at the output of every decoder layer, on the
same 410 sample/checkpoint units (Table~\ref{tab:diagnostics}b). Suppressing or
amplifying them drives accuracy from 32.7\% to 0\% in both directions: every
baseline-correct output becomes wrong. The same number of random dimensions
leaves 23.2\% and 22.9\%. Random residual perturbations also cost about ten
points, so the residual stream is sensitive overall, yet hot dimensions matter
far more on every subject and checkpoint (Appendix
Table~\ref{tab:residual_causal}).

\label{sec:diag_heads}
Attention load is also uneven: the top 3 heads per layer (9.4\% of heads) carry
23\% of train $C$ at the best checkpoint and 26\% after full training on Intermediate Algebra (23\% to 29\% on Precalculus;
Table~\ref{tab:diagnostics}a). Perturbing these heads is far
more damaging than perturbing random heads (Table~\ref{tab:diagnostics}b; pooled
hot-versus-random $p=0.0001$ and $p=0.0002$ over 84 sample/checkpoint units), but
the mechanism differs from MLP overload: hot-head perturbations mostly produce
unterminated, repetitive outputs (Appendix~\ref{app:diag_details}). Hot heads carry
the load needed for coherent generation.

\subsection{Load Growth Predicts Forgetting}
\label{sec:diag_forget}
\label{sec:diag_growth}
Over training, held-out accuracy falls while load concentration rises. On Intermediate Algebra the
best checkpoint is epoch 1; from epoch 1 to 15,
held-out accuracy falls from 47/130 to 34/130 while MLP-$C$ concentration rises
from 15\% to 72\% (Figure~\ref{fig:teaser}, panel~1; Table~\ref{tab:diagnostics}a);
the two are strongly anti-correlated across epochs ($r=-0.879$, permutation
$p=0.0001$). Table~\ref{tab:diagnostics}a shows that this growth appears in
$C$ and $G$ but not in $A$, and high MLP-$C$ exposure also predicts more
next-epoch flips from correct to wrong
(Appendix~\ref{app:diag_details}).

\label{sec:diag_retention}
Residual load also predicts forgetting, and so does head gradient exposure. Among the 47 Intermediate
Algebra samples that are correct at epoch 1, those with high residual-$C$
exposure retain their correct answer far less often than those with low exposure
(30.4\% vs 66.7\%, $p=0.0092$; Table~\ref{tab:diagnostics}c), and the effect holds
for all three residual channels. Head $G$ exposure is an even stronger
predictor (26.1\% vs 70.8\%, $p=0.0011$), whereas head $C$ and MLP exposure do not predict retention at the end of training. Precalculus replicates the residual-$C$ effect (55.6\% vs 93.3\%,
$p=0.009$; Table~\ref{tab:diagnostics}c).

\subsection{Newly Hot Neurons Are the Harmful Part}
\label{sec:diag_newhot}
Not every hot neuron is harmful. At epoch 15, scaling the current top-2\% MLP-$C$
neurons down by 0.8 worsens teacher-forced loss by $+0.0121$, but splitting this
set by history resolves the effect: neurons that were already hot at epoch~1
(stable-hot) are useful, since scaling them down raises the loss by $+0.0567$,
whereas neurons that became hot later (new-hot) are harmful, since scaling them
down lowers the loss by $0.0505$. The same holds in
generation on 90 high-risk regressed sample/checkpoint pairs: scaling only the
new-hot neurons by 0.8 raises accuracy from 13/90 to 24/90, with 16 rescues and 5
harms, while a same-count random control reaches only 15/90.

\label{sec:diag_summary}
Because useful stable-hot neurons coexist with harmful late-emerging ones,
permanently suppressing hot units is not the answer; instead, the remaining network
should learn to carry the computation without them, which motivates \textsc{PathBalance}.

\section{\textsc{PathBalance}: Load-Aware Training}
\label{sec:method}
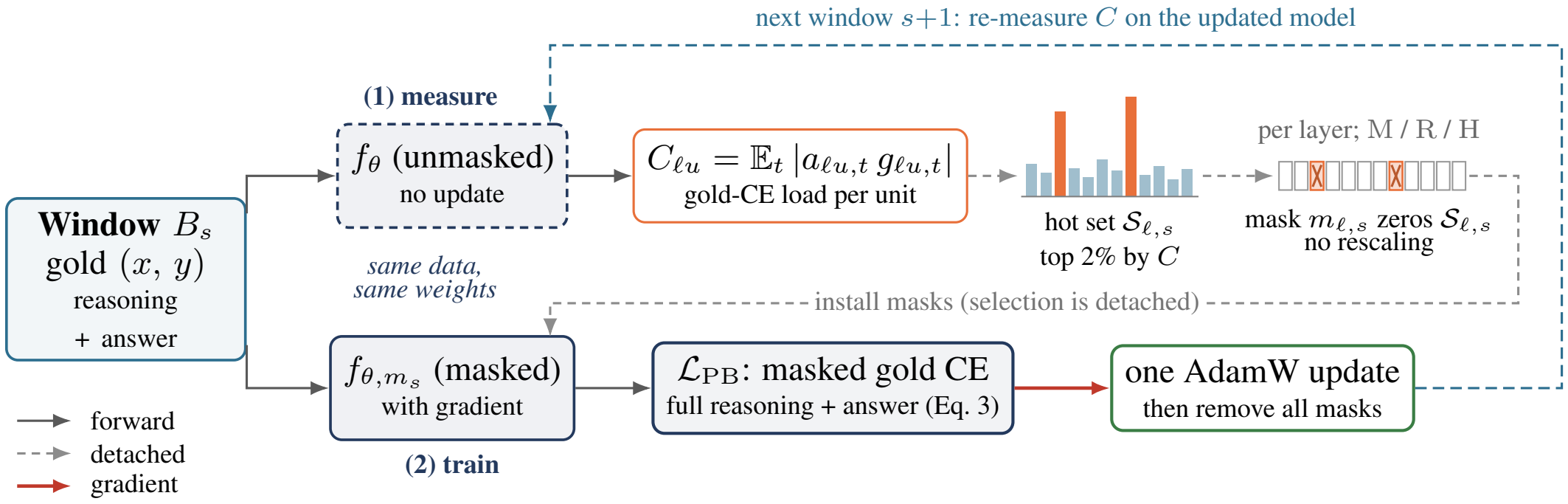
\begin{figure}[t]
\centering
\resizebox{\linewidth}{!}{%
\definecolor{pbnavy}{HTML}{23395D}%
\begin{tikzpicture}[font=\footnotesize, >={Latex[length=1.7mm,width=1.3mm]},
  card/.style={draw=#1, fill=#1!6, rounded corners=3pt, line width=0.7pt, align=center,
               inner sep=3.5pt, text width=1.95cm},
  model/.style={draw=pbnavy, fill=pbnavy!7, rounded corners=3pt, line width=0.7pt,
                align=center, minimum width=2.1cm, minimum height=0.95cm},
  op/.style={draw=#1, fill=white, rounded corners=3pt, line width=0.6pt, align=center,
             inner sep=3.5pt},
  op/.default=gray!55,
  fwd/.style={->, line width=0.6pt, draw=black!65},
  det/.style={->, line width=0.6pt, draw=black!45, dash pattern=on 2.2pt off 1.6pt},
  grad/.style={->, line width=0.9pt, draw=pbup},
  nxt/.style={->, line width=0.6pt, draw=pbblue, dash pattern=on 3pt off 1.6pt}]

\node[card=pbblue] (in) at (0,0.8)
  {\textbf{Window} $B_s$\\gold $(x,\,y)$\\[-1pt]{\scriptsize reasoning + answer}};

\node[model, dash pattern=on 2.2pt off 1.6pt] (m1) at (3.0,1.75)
  {$f_\theta$ (unmasked)\\[-1pt]{\scriptsize no update}};
\node[model] (m2) at (3.0,-0.2)
  {$f_{\theta,m_s}$ (masked)\\[-1pt]{\scriptsize with gradient}};
\node[font=\scriptsize\itshape, text=pbnavy, align=center] at (2.75,0.8) {same data,\\[-2pt]same weights};
\node[font=\scriptsize\bfseries, text=pbnavy, anchor=south] at ([xshift=-2mm]m1.north) {(1) measure};
\node[font=\scriptsize\bfseries, text=pbnavy, anchor=north] at (m2.south) {(2) train};

\node[op=pborange] (c) at (6.2,1.75)
  {$C_{\ell u}=\mathbb{E}_t\,|a_{\ell u,t}\,g_{\ell u,t}|$\\[-1pt]{\scriptsize gold-CE load per unit}};

\begin{scope}[shift={(8.15,1.56)}]
  \foreach \h [count=\i] in {0.30,0.22,0.78,0.26,0.18,0.34,0.24,0.92,0.20,0.28,0.16,0.25} {
    \pgfmathsetmacro{\x}{0.13*\i}
    \ifnum\i=3 \fill[pborange] (\x,0) rectangle ++(0.095,\h);
    \else\ifnum\i=8 \fill[pborange] (\x,0) rectangle ++(0.095,\h);
    \else \fill[pbblue!45] (\x,0) rectangle ++(0.095,\h); \fi\fi
  }
  \draw[black!50, line width=0.4pt] (0.08,0) -- (1.71,0);
  \node[font=\scriptsize, align=center, anchor=north] at (0.9,-0.02)
    {hot set $\mathcal{S}_{\ell,s}$\\[1pt]top 2\% by $C$};
\end{scope}

\begin{scope}[shift={(10.6,1.62)}]
  \foreach \i in {1,...,12} {
    \pgfmathsetmacro{\x}{0.145*(\i-1)}
    \ifnum\i=3 \draw[pborange, fill=pborange!25, line width=0.5pt] (\x,0) rectangle ++(0.12,0.26);
      \draw[pborange!80!black, line width=0.6pt] (\x+0.02,0.03) -- ++(0.08,0.2) (\x+0.02,0.23) -- ++(0.08,-0.2);
    \else\ifnum\i=8 \draw[pborange, fill=pborange!25, line width=0.5pt] (\x,0) rectangle ++(0.12,0.26);
      \draw[pborange!80!black, line width=0.6pt] (\x+0.02,0.03) -- ++(0.08,0.2) (\x+0.02,0.23) -- ++(0.08,-0.2);
    \else \draw[black!40, fill=white, line width=0.4pt] (\x,0) rectangle ++(0.12,0.26); \fi\fi
  }
  \node[font=\scriptsize, align=center, anchor=north] at (0.83,-0.05)
    {mask $m_{\ell,s}$ zeros $\mathcal{S}_{\ell,s}$\\[-2pt]no rescaling};
  \node[font=\scriptsize, text=black!60, anchor=south] at (0.83,0.3)
    {per layer; $\mathrm{M}$ / $\mathrm{R}$ / $\mathrm{H}$};
\end{scope}

\node[op=pbnavy, fill=pbnavy!6, line width=0.8pt] (loss) at (6.5,-0.2)
  {$\mathcal{L}_{\rm PB}$: masked gold CE\\[-1pt]{\scriptsize full reasoning + answer (Eq.~\ref{eq:masked_ce})}};
\node[op=pbgreen, line width=0.8pt] (upd) at (10.45,-0.2)
  {one AdamW update\\[-1pt]{\scriptsize then remove all masks}};

\draw[fwd] ([yshift=-1.5mm]in.north east) |- (m1.west);
\draw[fwd] ([yshift=1.5mm]in.south east) |- (m2.west);
\draw[fwd] (m1) -- (c);
\draw[det] (c) -- (8.2,1.75);
\draw[det] (9.9,1.75) -- (10.55,1.75);
\draw[det] (12.35,1.75) -- (12.8,1.75) -- (12.8,0.58) -- (3.9,0.58) -- (3.9,0.27);
\node[font=\scriptsize, text=black!55, fill=white, inner sep=1.5pt] at (8.1,0.58) {install masks (selection is detached)};
\draw[fwd] (m2) -- (loss);
\draw[grad] (loss) -- (upd);
\draw[nxt] (upd.east) -- (13.2,-0.2) -- (13.2,2.95) -- node[above, font=\scriptsize, text=pbblue]
  {next window $s{+}1$: re-measure $C$ on the updated model} (3.9,2.95) -- (3.9,2.23);

\begin{scope}[shift={(-1.0,-0.5)}, font=\scriptsize]
  \draw[fwd] (0,0) -- (0.5,0); \node[anchor=west] at (0.55,0) {forward};
  \draw[det] (0,-0.3) -- (0.5,-0.3); \node[anchor=west] at (0.55,-0.3) {detached};
  \draw[grad] (0,-0.6) -- (0.5,-0.6); \node[anchor=west] at (0.55,-0.6) {gradient};
\end{scope}
\end{tikzpicture}}
\caption{One \textsc{PathBalance} training update. (1)~An unmasked pass measures the load
$C$ of every unit, and the top 2\% per layer and site (12.5\% of heads) are masked without
rescaling. (2)~The same window is trained with masked CE; after one AdamW update the masks are
removed and $C$ is measured again. Inference uses the unmasked model.}
\label{fig:workflow}
\end{figure}

\textsc{PathBalance} removes the currently hot units at every update, so the rest of
the network must learn the correct solution without them (Figure~\ref{fig:workflow}).

\subsection{Method}
\label{sec:method_rule}

Each update begins with a fresh measurement of load. Let the window $B_s$ contain all microbatches of optimizer update $s$, with $T_s$
supervised target tokens, where $\mathcal{T}(y)$ denotes the supervised target positions of $y$. We first run the \emph{unmasked} model on $B_s$, backpropagate the
gold CE, and accumulate $C$ (Eq.~\ref{eq:agc}); no optimizer step is taken and
the resulting parameter gradients are discarded. \textsc{PathBalance} can mask hot
units in three model parts, and we name each masking setting by the part it
masks: $\mathbf{M}$ masks MLP neurons, $\mathbf{R}$ residual dimensions, and
$\mathbf{H}$ attention heads; combinations such as $\mathrm{M{+}R}$ mask several parts at once.
Throughout, ``MLP'', ``residual'', and ``heads'' refer to the model parts
themselves, and $\mathrm{M}$, $\mathrm{R}$, and $\mathrm{H}$ only to masking settings. For each targeted part and
layer, the hot set $\mathcal{S}_{\ell,s}$ consists of the top $k=\max(1,\lfloor0.02d\rfloor)$
units of width $d$ by current $C$, or the top 12.5\% of output heads. The hot set
is always computed from the current model and batch, with no moving average or
fixed SFT hot set.

Training then uses masked gold supervision: a binary mask $m_{\ell,s}$ zeros the
entire hot set ($m_s=\{m_{\ell,s}\}$ collects the masks of all layers and targeted parts), shared across the examples
and positions of the window and without inverted-dropout rescaling. On the
\emph{same data} we then optimize only
\begin{equation}
 \loss_{\rm PB}(\theta;m_s)=
 -\frac{1}{T_s}\sum_{(x,y)\in B_s}\sum_{t\in\mathcal{T}(y)}
 \log p_{\theta,m_s}(y_t\mid x,y_{<t}),
 \label{eq:masked_ce}
\end{equation}
the teacher-forced CE over the whole supplied reasoning and answer. Mask
selection is detached, there is one AdamW update per window, and the masks are
recomputed for the next window (pseudocode in Appendix Algorithm~\ref{alg:pathbalance}).
There is no auxiliary loss, no teacher imitation, and no change at inference:
validation and test use the unmasked model. The extra measurement pass increases the cost of a training step by about 2.0--2.3$\times$ (Appendix~\ref{app:cost}).

This gives other units a learning signal they lack under SFT, and because the mask
follows the current load, newly hot units (Section~\ref{sec:diag_newhot}) are removed as soon as they emerge.

\subsection{Intervention Sites}
\label{sec:hooks}
Each decoder layer $\ell$ updates the residual stream $h_\ell$ in two steps
(normalization omitted), $u_\ell=h_\ell+W_O^{\ell}[o_{\ell,1};\dots;o_{\ell,n_h}]$ and
$h_{\ell+1}=u_\ell+W_{\rm down}^{\ell}z_\ell$, where $o_{\ell,j}$ is the output vector
of attention head $j$ and $z_\ell=\phi(W_{\rm gate}^{\ell}u_\ell)\odot W_{\rm up}^{\ell}u_\ell$
is the gated MLP activation. Each mask zeros the hot entries of one of these
quantities (illustrated in Appendix Figure~\ref{fig:hooks}):
\begin{itemize}
\item \textbf{$\mathbf{M}$:} hot entries of $z_\ell$, which removes those neurons'
columns of $W_{\rm down}$ from this layer's MLP update and nothing else.
\item \textbf{$\mathbf{H}$:} hot head outputs $o_{\ell,j}$ before $W_O$, which removes
those heads' entire contribution to the layer (for the hybrid \texttt{Qwen3.5},
see Appendix~\ref{app:pseudocode}).
\item \textbf{$\mathbf{R}$:} hot coordinates of $h_{\ell+1}$ after both additions.
Because $h_{\ell+1}$ also carries what earlier layers wrote, $\mathbf{R}$ removes
that information too and is broader than a same-size $\mathbf{M}$ or $\mathbf{H}$.
\end{itemize}
Each setting masks its hot units in every layer at once, which matches (within one point) or beats
random-layer masking (Appendix~\ref{app:layers}).

\subsection{Experimental Setup}
\label{sec:training_setup}
We fine-tune \texttt{Qwen3-0.6B}, \texttt{Qwen3-1.7B},
\texttt{Qwen3-4B}, \texttt{Qwen3.5-0.8B}, and \texttt{Qwen3.5-2B}
\citep{qwen2025qwen3,qwen2026qwen35} from their released checkpoints
(Appendix Table~\ref{tab:architectures}; checkpoint links in Appendix~\ref{app:protocol}), with thinking disabled. We use full fine-tuning
with all parameters trainable. The
benchmarks are GSM8K \citep{cobbe2021gsm8k} and the Intermediate Algebra and
Precalculus subjects of MATH \citep{hendrycks2021measuring}. A fixed 10\% of each
official training set is held out for validation, and the official test sets are
used only for the final evaluation.

SFT and \textsc{PathBalance} share every optimization setting within a comparison
(AdamW, learning rate $2\times10^{-5}$; Appendix Table~\ref{tab:training_protocol}). Validation accuracy is
computed every 60 steps, training stops after ten checks without improvement, and the
test set is evaluated once, at the best checkpoint.

Evaluation uses greedy vLLM generation \citep{kwon2023vllm} without masks;
GSM8K answers are matched numerically, MATH answers with \texttt{math-verify}
\citep{huggingface2025mathverify} (Appendix~\ref{app:protocol}).

\subsection{Main Results}
\label{sec:training_results}
Table~\ref{tab:training_results} reports test accuracy for SFT and every component
setting on all five models and three datasets. Paired uncertainty is in Appendix Table~\ref{tab:paired}, and further results in Appendix~\ref{app:results}.

\begin{table}[!h]
\centering\footnotesize
\setlength{\tabcolsep}{3pt}
\caption{Test accuracy (\%) across the three datasets. All rows use full fine-tuning. Parentheses show signed percentage-point differences from the matched SFT baseline within each dataset and model. Each setting masks the full hot pool of the listed components (top-2\% MLP neurons / residual dimensions; 12.5\% of heads) in all layers.}
\label{tab:training_results}
\scalebox{0.85}{%
\begin{tabular}{>{\bfseries\boldmath}lrrrrr}
\toprule
Setting & \textbf{\texttt{Q3-0.6B}} & \textbf{\texttt{Q3-1.7B}} & \textbf{\texttt{Q3.5-0.8B}} & \textbf{\texttt{Q3.5-2B}} & \textbf{\texttt{Q3-4B}} \\
\midrule
\multicolumn{6}{c}{\textbf{GSM8K}} \\
\midrule
SFT & 47.61 & 79.38 & 46.25 & 63.08 & 92.95 \\
$\mathrm{M}$ & 63.00 (+15.39) & 81.12 (+1.74) & 55.88 (+9.63) & 77.33 (+14.25) & 93.63 (+0.68) \\
$\mathrm{R}$ & 63.61 (+16.00) & 80.89 (+1.52) & 55.04 (+8.79) & 77.26 (+14.18) & 92.87 (-0.08) \\
$\mathrm{H}$ & 61.79 (+14.18) & 80.74 (+1.36) & 54.89 (+8.64) & 75.66 (+12.59) & 93.18 (+0.23) \\
$\mathrm{M{+}R}$ & 63.00 (+15.39) & 80.89 (+1.52) & 56.56 (+10.31) & 77.18 (+14.10) & 92.72 (-0.23) \\
$\mathrm{M{+}H}$ & 62.09 (+14.48) & 80.74 (+1.36) & 55.72 (+9.48) & 77.56 (+14.48) & 93.78 (+0.83) \\
$\mathrm{M{+}R{+}H}$ & 62.62 (+15.01) & 80.89 (+1.52) & 56.10 (+9.86) & 77.33 (+14.25) & 93.18 (+0.23) \\
\midrule
\multicolumn{6}{c}{\textbf{Intermediate Algebra}} \\
\midrule
SFT & 9.97 & 15.95 & 9.52 & 16.83 & 30.45 \\
$\mathrm{M}$ & 31.67 (+21.71) & 55.04 (+39.09) & 13.62 (+4.10) & 32.12 (+15.28) & 80.62 (+50.17) \\
$\mathrm{R}$ & 34.22 (+24.25) & 57.59 (+41.64) & 19.05 (+9.52) & 50.06 (+33.22) & 79.62 (+49.17) \\
$\mathrm{H}$ & 32.12 (+22.15) & 56.59 (+40.64) & 17.83 (+8.31) & 40.86 (+24.03) & 79.96 (+49.50) \\
$\mathrm{M{+}R}$ & 34.77 (+24.81) & 56.59 (+40.64) & 19.27 (+9.75) & 47.62 (+30.79) & 80.29 (+49.83) \\
$\mathrm{M{+}H}$ & 32.23 (+22.26) & 57.48 (+41.53) & 21.48 (+11.96) & 50.28 (+33.44) & 79.96 (+49.50) \\
$\mathrm{M{+}R{+}H}$ & 32.78 (+22.81) & 57.03 (+41.09) & 21.48 (+11.96) & 46.62 (+29.79) & 80.07 (+49.61) \\
\midrule
\multicolumn{6}{c}{\textbf{Precalculus}} \\
\midrule
SFT & 9.71 & 18.13 & 9.71 & 15.20 & 34.62 \\
$\mathrm{M}$ & 28.94 (+19.23) & 51.83 (+33.70) & 12.45 (+2.75) & 16.48 (+1.28) & 83.88 (+49.27) \\
$\mathrm{R}$ & 33.70 (+23.99) & 59.52 (+41.39) & 23.44 (+13.74) & 50.18 (+34.98) & 81.32 (+46.70) \\
$\mathrm{H}$ & 28.02 (+18.32) & 53.85 (+35.71) & 17.03 (+7.33) & 37.00 (+21.79) & 78.21 (+43.59) \\
$\mathrm{M{+}R}$ & 34.80 (+25.09) & 60.26 (+42.12) & 24.91 (+15.20) & 58.42 (+43.22) & 82.05 (+47.44) \\
$\mathrm{M{+}H}$ & 37.00 (+27.29) & 55.49 (+37.36) & 27.66 (+17.95) & 52.56 (+37.36) & 80.59 (+45.97) \\
$\mathrm{M{+}R{+}H}$ & 37.55 (+27.84) & 57.51 (+39.38) & 31.32 (+21.61) & 58.24 (+43.04) & 81.68 (+47.07) \\
\bottomrule
\end{tabular}}
\end{table}

\textsc{PathBalance} improves over SFT almost everywhere. On MATH, every model
improves under every component setting. The largest gain on each subject
is 50.17 points on \texttt{Qwen3-4B} Intermediate Algebra (30.45\% to 80.62\%
with $\mathrm{M}$) and 49.27 points on \texttt{Qwen3-4B} Precalculus (34.62\% to 83.88\% with
$\mathrm{M}$), and \texttt{Qwen3-1.7B} gains more than 33 points in every MATH cell. On GSM8K,
gains reach 16.00 points for \texttt{Qwen3-0.6B} ($\mathrm{R}$) and 14.48 points for
\texttt{Qwen3.5-2B} ($\mathrm{M{+}H}$); they are smaller where SFT is already strong
(\texttt{Qwen3-1.7B}, $+1.4$ to $+1.7$) and within one point for
\texttt{Qwen3-4B}, whose SFT baseline is already 92.95\%.

The best setting depends on the model: on \texttt{Qwen3.5-2B} Precalculus,
$\mathrm{M}$ gains 1.28 points, whereas $\mathrm{R}$ gains 34.98 and $\mathrm{M{+}R}$ 43.22. $\mathrm{R}$ and the combined
settings are consistently strong on the hybrid \texttt{Qwen3.5} models, while
\texttt{Qwen3-4B} benefits similarly from every component. Masking the whole
decoder, not only MLP neurons, therefore matters.

\subsection{Ablation: Where Does the Load Go?}
\label{sec:redistribution}
To test whether selecting units by load is what matters, and where the load goes,
we retrain \texttt{Qwen3-4B} on Intermediate Algebra with the main
25-epoch learning-rate schedule and validation-based checkpoint selection: SFT,
random dropout of 2\% or 10\% of MLP neurons, hot 2\% dropout, and three variants
that add the removed activation energy back to the remaining or least-loaded
neurons. For each run we report test accuracy and measure clean MLP $C$ at the
same epoch on the same 32 held-out questions, comparing against SFT's own hot
(top-2\%) and cold (bottom-10\%) neurons in each layer
(Table~\ref{tab:redistribution}).

\begin{table}[!h]
\centering\footnotesize
\setlength{\tabcolsep}{3pt}
\caption{Ablation and load redistribution (\texttt{Qwen3-4B}, Intermediate Algebra). Left: test accuracy. Right: clean MLP load $C$ at the same epoch for every run, on 32 held-out questions. Top-2\%: the model's own top-2\% share of $C$; overlap: fraction of its hot neurons that are SFT-hot; $\Delta$ hot/cold: change from same-epoch SFT in the $C$ share of SFT's top-2\% / bottom-10\% neurons; dist.: total-variation distance from SFT's $C$ distribution.}
\label{tab:redistribution}
\scalebox{0.9}{%
\begin{tabular}{lrrrrrrr}
\toprule
& \multicolumn{2}{c}{Test accuracy} & \multicolumn{5}{c}{Load at the same epoch} \\
\cmidrule(lr){2-3}\cmidrule(lr){4-8}
Run & Test & $\Delta$ SFT & Top-2\% & Overlap & $\Delta$ hot & $\Delta$ cold & Dist. \\
 & (\%) & (pp) & $C$ (\%) & (\%) & (pp) & (pp) & (\%) \\
\midrule
SFT & 30.45 & -- & 12.21 & 100.0 & 0 & 0 & 0 \\
\midrule
\multicolumn{8}{c}{\textit{Controls}} \\
Random 2\% & 28.79 & -1.66 & 12.18 & 75.6 & -0.78 & +0.34 & 8.49 \\
Random 10\% & 32.12 & +1.66 & 12.36 & 68.3 & -1.09 & +0.49 & 10.89 \\
\midrule
\textbf{Hot 2\% (ours)} & 80.62 & +50.17 & 13.10 & 59.8 & -1.22 & +0.84 & 13.62 \\
\midrule
\multicolumn{8}{c}{\textit{Ablation: explicit amplification}} \\
+ amplify remaining & 80.62 & +50.17 & 13.50 & 55.6 & -1.35 & +1.05 & 15.62 \\
+ amplify bottom 5\% & 80.40 & +49.94 & 14.16 & 57.2 & -0.73 & +0.60 & 15.69 \\
+ amplify bottom 20\% & 82.06 & +51.61 & 14.12 & 56.4 & -0.85 & +0.59 & 16.23 \\
\bottomrule
\end{tabular}}
\end{table}

Selecting units by load is what matters. Hot 2\% dropout gains 50.17 points over
SFT, whereas random dropout of the same number of neurons, or of five times as
many, stays within two points of SFT (Table~\ref{tab:redistribution}, left). The
gain comes from \emph{which} neurons are masked, not from dropout itself.

Hot dropout also moves load from SFT's hot neurons to its previously cold ones:
at the same epoch, SFT's hot neurons carry 1.22 points less of the load and its cold
neurons 0.84 points more (Table~\ref{tab:redistribution}, right), and random dropout moves much less load onto SFT's cold neurons, even at 10\%. Hot dropout also
changes more neuron identities than either random control (lower overlap).

Amplifying the remaining neurons after masking keeps the accuracy of hot
dropout and gives the largest shift from hot to cold neurons of all runs. All hot-based variants reach 80.4--82.1\%, so the
benefit is robust to how the removed energy is handled, and we keep the simpler
method. The model's own top-2\% share stays close to SFT's, so
\textsc{PathBalance} moves load across neurons rather than flattening it.

\subsection{Why Does SFT Fall Behind?}
\label{sec:why_sft}
\begin{figure}[t]
\centering
\includegraphics[width=\linewidth]{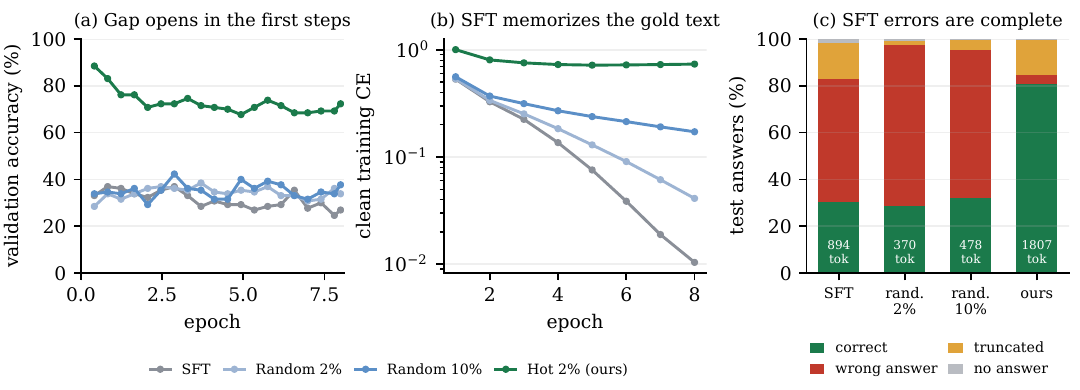}
\caption{Why SFT falls behind (\texttt{Qwen3-4B}, Intermediate Algebra, four of the runs of
Table~\ref{tab:redistribution}). (a) Validation accuracy every 60 steps. (b) Clean
(unmasked) training CE on the gold solutions, averaged per epoch. (c) Outcome
of every test answer at the selected checkpoint, with mean length (exclusive
categories, unlike Table~\ref{tab:behavior}).}
\label{fig:why_sft}
\end{figure}

The ablation runs also explain the size of the gap (Figure~\ref{fig:why_sft}).
The four runs share the data, schedule, and seed; they differ only in the
training mask.

\vspace{-0.2em}
The gap opens immediately. At the first check (step 60), hot dropout already reaches 88.5\%,
whereas SFT and random dropout reach 28.5--33.8\%; the ordering then holds
throughout training (Figure~\ref{fig:why_sft}a). Hot dropout thus
follows a different trajectory from the start, beyond avoiding late overfitting.

With continued training, SFT memorizes the gold text: measured without masks, its
training CE on the supplied solutions falls from 0.53 to 0.010,
and random dropout also falls far below hot dropout, which stays near 0.73
(Figure~\ref{fig:why_sft}b). Removing the units that carry the fit at every update
prevents this memorization, which is why SFT never recovers; the gap itself is
already present at the first validation checks, where both models reach their
best checkpoints.

Finally, SFT fails by reasoning incorrectly, not by format: most of its failures
are complete answers with a wrong result (474 of 903 test questions, against 38
for \textsc{PathBalance}), while truncation and missing answers are secondary
(Figure~\ref{fig:why_sft}c; all models in Appendix~\ref{app:output_audit}). SFT and random dropout also write much shorter
answers than \textsc{PathBalance}, closer to the short supplied solutions, whereas \textsc{PathBalance} keeps writing full derivations. Imitating the concise training solutions thus shortens the
model's reasoning, and masking the hot units prevents it.

\section{Limitations}
\label{sec:discussion}
Our study is limited to full fine-tuning of \texttt{Qwen3} and \texttt{Qwen3.5} models
on mathematical reasoning, with one seed and one shared recipe per comparison;
results on other domains, model families, seeds, and models beyond 4B parameters remain
to be established. We use one masking fraction (2\% of units, 12.5\% of heads) for all
models without per-model tuning, so the reported gains may not be the best achievable.
The measurement pass increases the cost of a training step by about 2.0--2.3$\times$; refreshing masks every
few updates may retain most of the benefit at lower cost. Our
redistribution analysis shows that load moves from SFT's hot neurons to previously
cold ones; which functions these neurons take on is left for mechanistic study. We
evaluate with greedy, non-thinking generation under fixed token budgets;
sampling or thinking-mode decoding may differ
(Appendix~\ref{app:discussion}).

\section{Conclusion}
\label{sec:conclusion}
We presented \textsc{PathBalance} as both a diagnostic of internal dependence
and a training intervention. Activation-gradient measurements reveal
concentrated, component-specific load that activation magnitude alone misses;
controlled probes show that hot MLP neurons, residual dimensions, and heads are
disproportionately load-bearing, and that newly hot MLP units are the harmful part. Masking the
currently hot units during fine-tuning, and learning from correct reasoning and
answers without them, improves over matched SFT almost everywhere across five models and three
datasets, with no change to the inference architecture. Compared with random
dropout of the same size, it moves more load onto previously cold neurons,
redistributing load rather than flattening it.

Future work includes larger models, other domains and model families, and
reinforcement-learning fine-tuning; cheaper mask refreshing every few updates;
per-model and per-part masking rates; and a mechanistic study of which functions
the newly loaded units take on.

\section*{AI Use Statement}

Generative AI tools were used to  assist with drafting and editing the manuscript, format \LaTeX{} content, and support the design of scientific figures. All AI-assisted suggestions and outputs were reviewed by the authors for correctness, relevance, and originality. The authors take full responsibility for the final methodology, experiments, claims, and presentation.

\section*{Reproducibility Statement}

The load measurement and diagnostic protocol are specified in Section~\ref{sec:problem}
and Appendices~\ref{app:diag_details} and~\ref{app:diagnostic_protocol}. The \textsc{PathBalance} objective, hot-set selection,
and masking sites are given in Section~\ref{sec:method}, with pseudocode in Appendix
Algorithm~\ref{alg:pathbalance}. Section~\ref{sec:training_setup} and
Appendix~\ref{app:setup} give models, data splits, optimization, and checkpoint
selection, and Appendix~\ref{app:protocol} documents checkpoint identities, answer
extraction, and scoring. Code and configurations for all reported runs are available via the
link in the abstract.

\section*{Ethics Statement}

This study fine-tunes publicly released models on public mathematical reasoning
benchmarks and involves no human subjects or personal data. Accuracy on these
benchmarks does not establish reliability for educational or other consequential
deployment. We report generation failures such as truncation and missing answers
(Appendix~\ref{app:output_audit}) to avoid overstating reliability, and the supplied
reference solutions may themselves contain errors.

\bibliography{iclr2026_conference}
\bibliographystyle{iclr2026_conference}
\clearpage
\appendix
\section{Additional Diagnostic Details}
\label{app:diag_details}
\paragraph{Hot heads and generation coherence.}
On the 28 high-risk Intermediate Algebra samples at three checkpoints (84
sample/checkpoint units), only 8/84 hot-suppressed and 18/84 hot-amplified
generations terminate normally, with mean 4-gram repetition of 0.58 and 0.75,
compared with 78/84 and 0.11 for the same-count random-head control.

\paragraph{Sample-level MLP exposure.}
Among Intermediate Algebra examples that are correct at a given epoch, high
exposure to train-hot MLP-$C$ predicts a larger drop in correctness at the next
epoch than low exposure (31.3\% vs 23.2\%, $p=0.0364$), with the strongest signal
in early layers (layer 7: 36.6\% vs 17.9\%, $p=0.0002$).

\begin{table}[!h]
\caption{Residual causal probe per subject and checkpoint (pooled in Table~\ref{tab:diagnostics}b).
The train-hot residual-$C$ dimensions (top 2\%, 51 of 2560 per layer) or the same number of
random dimensions are scaled at every decoder layer's output during generation.}
\label{tab:residual_causal}
\begin{center}
\small
\setlength{\tabcolsep}{4pt}
\begin{tabular}{llcccccc}
\toprule
& & & & \multicolumn{2}{c}{\textbf{Suppress 0.1$\times$}} & \multicolumn{2}{c}{\textbf{Amplify 2.0$\times$}} \\
\cmidrule(lr){5-6}\cmidrule(lr){7-8}
\textbf{Subject} & \textbf{Checkpoint} & \textbf{$n$} & \textbf{Baseline} & \textbf{Hot} & \textbf{Random} & \textbf{Hot} & \textbf{Random} \\
\midrule
Precalculus & best (4) & 75 & 34.7\% & \textcolor{pbup}{\textbf{0.0\%}} & \textcolor{pbgreen}{\textbf{24.0\%}} & \textcolor{pbup}{\textbf{0.0\%}} & \textcolor{pbgreen}{\textbf{25.3\%}} \\
Precalculus & last (15) & 75 & 36.0\% & \textcolor{pbup}{\textbf{0.0\%}} & \textcolor{pbgreen}{\textbf{22.7\%}} & \textcolor{pbup}{\textbf{0.0\%}} & \textcolor{pbgreen}{\textbf{28.0\%}} \\
Int.\ Algebra & best (1) & 130 & 34.6\% & \textcolor{pbup}{\textbf{0.0\%}} & \textcolor{pbgreen}{\textbf{26.9\%}} & \textcolor{pbup}{\textbf{0.0\%}} & \textcolor{pbgreen}{\textbf{26.9\%}} \\
Int.\ Algebra & epoch 8 & 130 & 27.7\% & \textcolor{pbup}{\textbf{0.0\%}} & \textcolor{pbgreen}{\textbf{19.2\%}} & \textcolor{pbup}{\textbf{0.0\%}} & \textcolor{pbgreen}{\textbf{14.6\%}} \\
\bottomrule
\end{tabular}
\end{center}
\end{table}

\begin{table}[t]
\caption{The three load channels and the evidence for each component. $C=\mathbb{E}_t|a\,g|$
combines activation and gradient information; darker cells mark stronger support.}
\label{tab:agc}
\label{tab:component_channel_heatmap}
\begin{center}
\small
\setlength{\tabcolsep}{3pt}
\begin{tabular}{lp{0.20\linewidth}ccc}
\toprule
\textbf{Channel} & \textbf{Meaning} & \textbf{Heads} & \textbf{MLP} & \textbf{Residual} \\
\midrule
$A$ & Activation strength & \weakcell{flat/mixed} & \weakcell{mostly flat} & \midcell{retention signal} \\
$G$ & Learning pressure & \midcell{retention signal} & \midcell{growth signal} & \midcell{retention signal} \\
$C$ & Attribution (load) & \midcell{uneven and causal} & \strongcell{growth, causal, rescue} & \strongcell{causal, best predictor} \\
\bottomrule
\end{tabular}
\end{center}
\end{table}

\begin{table}[t]
\caption{Main diagnostic settings. The MLP and residual causal probes pool the best and a later checkpoint of each subject (410 sample/checkpoint units). Causal probes do not update checkpoint weights; they only intervene during generation.}
\label{tab:setup}
\begin{center}
\footnotesize
\setlength{\tabcolsep}{3pt}
\begin{tabular}{p{0.18\linewidth}p{0.23\linewidth}p{0.19\linewidth}p{0.29\linewidth}}
\toprule
\textbf{Use} & \textbf{Subject} & \textbf{Held-out size} & \textbf{Checkpoints} \\
\midrule
Causal MLP/residual probes & Precalculus & 75 & best epoch 4, last epoch 15 \\
Causal MLP/residual probes & Intermediate Algebra & 130 & best epoch 1, epoch 8 \\
MLP trajectory & Intermediate Algebra & 130 & epochs 1--15 \\
Head causal probes & Intermediate Algebra & 28 high-risk samples & best epoch 1, epoch 8, epoch 15 \\
New-hot rescue & Intermediate Algebra & 90 high-risk sample/checkpoint pairs & epochs 8, 10, 13, 15 \\
\bottomrule
\end{tabular}
\end{center}
\end{table}

\paragraph{Cohorts and scope.}
The 75/130 held-out examples here are validation-sized diagnostic cohorts,
not the official 546/903-example test sets used later. The 410 MLP probe units
comprise 150 Precalculus and 260 Intermediate Algebra sample/checkpoint pairs;
repeated measurements of the same problem are not independent examples.
Probe baselines are regenerated with the probe's own generation cap and may
therefore differ slightly from the training-time held-out evaluation (e.g., 45 vs
47 of 130 at epoch 1).
The diagnostic probes use nearest-integer rounding (195 of 9728 MLP neurons;
51 of 2560 residual dimensions) rather than the floor rounding of the training
rule (194 MLP neurons).

\paragraph{What these diagnostics establish.}
The interventions demonstrate component-specific sensitivity of fixed models;
the selective new-hot rescue supports a harmful contribution on the tested
high-risk subset. They do not identify a universal natural-load threshold,
prove that all concentration causes overfitting, or equate mathematical errors
with hallucination. The 3.0$\times$ point of the dose curve uses fewer pairs than the other points and should not be
interpreted as a fully matched five-dose experiment. The epoch correlation
and layer-wise transition tests are exploratory; time dependence, repeated
examples, sample difficulty, and multiple comparisons limit causal interpretation.
These distinctions motivate testing a training intervention rather than
assuming that suppressing every hot unit at inference is beneficial.

\section{Method Details}
\label{app:method}
\subsection{Layer Selection}
\label{app:layers}
\begin{table}[!h]
\centering\footnotesize
\setlength{\tabcolsep}{3pt}
\caption{Layer-selection ablation for $\mathrm{M}$ on GSM8K. Test accuracy (\%); parentheses show signed percentage-point differences from the matched SFT baseline. Every cell uses the same scorer and model-specific generation budget as its SFT baseline. Top-2\% pools throughout; all models use full fine-tuning.}
\label{tab:layers}
\begin{tabular}{lrrrr}
\toprule
Masked layers & \texttt{Q3-0.6B} & \texttt{Q3-1.7B} & \texttt{Q3.5-0.8B} & \texttt{Q3.5-2B} \\
\midrule
SFT & 47.61 & 79.38 & 46.25 & 63.08 \\
All layers & 63.00 (+15.39) & 81.12 (+1.74) & 55.88 (+9.63) & 77.33 (+14.25) \\
Random 25\% of layers & 61.71 (+14.10) & 81.35 (+1.97) & 51.10 (+4.85) & 62.40 (-0.68) \\
Random 50\% of layers & 63.76 (+16.15) & 79.91 (+0.53) & 48.67 (+2.43) & 60.12 (-2.96) \\
\bottomrule
\end{tabular}
\end{table}

Table~\ref{tab:layers} compares masking all layers with masking a random 25\% or
50\% of layers per update, using $\mathrm{M}$ on GSM8K. All-layer masking is clearly
best for both hybrid models and within one point of the best random-layer variant
for the \texttt{Qwen3} models, so all other experiments mask every layer.
In this ablation, we sample $\lceil qL\rceil$ layers without replacement
per optimizer update, with $q\in\{0.25,0.5,1\}$. This gives 7/14/28 layers
for the 28-layer models and 6/12/24 for the 24-layer models. Component masks may
interact serially; combining components is not equivalent to one stronger
mask on a shared set of neurons.

\paragraph{What the method encourages, and what it does not guarantee.}
When a hot unit is unavailable, the remaining computation must support the
gold target. This creates an opportunity for alternative features to learn.
However, the method does not assign a hot unit's knowledge to particular
receivers, constrain the final $C$ distribution to be flatter, or guarantee
that the unmasked model will use different units. Those are mechanistic
hypotheses, examined separately in Section~\ref{sec:redistribution}.

\subsection{Pseudocode and Intervention Sites}
\label{app:pseudocode}
\begin{algorithm}[t]
\caption{One \textsc{PathBalance} training update. SFT omits the measurement and masking steps and optimizes the
same token-normalized CE on the unmasked model.}
\label{alg:pathbalance}
\begin{algorithmic}[1]
\Require model $f_\theta$, accumulation window $B_s$ with $T_s$ supervised tokens,
target components $\mathcal{K}\subseteq\{\mathrm{M},\mathrm{R},\mathrm{H}\}$, hot fraction $\rho=2\%$
\State Reset load statistics; remove any intervention hooks
\For{each microbatch $b\in B_s$} \Comment{clean measurement pass, no update}
  \State Forward and backward gold CE on the unmasked model
  \State Accumulate $A$, $G$, $C$ (Eq.~\ref{eq:agc}) over all gold-prediction positions
\EndFor
\State Discard the parameter gradients of the measurement pass
\For{each component $k\in\mathcal{K}$ and layer $\ell$}
  \State $\mathcal{S}_{\ell,s}^{k}\gets$ top-$\max(1,\lfloor\rho\, d_k\rfloor)$ units by current $C$ \Comment{12.5\% for heads}
  \State Install a binary mask $m_{\ell,s}^{k}$ that zeros $\mathcal{S}_{\ell,s}^{k}$ (no rescaling)
\EndFor
\For{each microbatch $b\in B_s$} \Comment{masked training pass}
  \State $\loss_b\gets$ masked gold CE (Eq.~\ref{eq:masked_ce}); backpropagate $\tfrac{T_b}{T_s}\loss_b$
\EndFor
\State Apply one AdamW update; remove all masks
\If{step $s$ is a multiple of 60}
  \State Generate unmasked validation answers; keep the checkpoint if accuracy strictly improves
\EndIf
\end{algorithmic}
\end{algorithm}

\begin{figure}[t]
\centering
\resizebox{\linewidth}{!}{%
\begin{tikzpicture}[font=\small, >=stealth,
  blk/.style={draw, rounded corners=2pt, minimum height=0.9cm, align=center, fill=white},
  grp/.style={draw=pbgray!80!black, rounded corners=4pt, fill=pbgray},
  add/.style={draw, circle, inner sep=1.2pt, fill=white},
  mask/.style={draw=pborange, fill=pborange!15, rounded corners=2pt, inner sep=2.5pt, font=\scriptsize\bfseries, text=pborange!80!black}]
  \node[grp, minimum width=4.6cm, minimum height=1.9cm] (attn) at (3.1,0.6) {};
  \node[font=\scriptsize, anchor=north west, text=black!70] at (attn.north west) {attention};
  \node[blk, minimum width=1.5cm] (heads) at (2.2,0.5) {heads};
  \node[blk, minimum width=0.9cm] (wo) at (4.3,0.5) {$W_O$};
  \node[mask] (hm) at (3.3,0.5) {$\mathbf{H}$};
  \node[grp, minimum width=4.6cm, minimum height=1.9cm] (mlp) at (9.1,0.6) {};
  \node[font=\scriptsize, anchor=north west, text=black!70] at (mlp.north west) {MLP};
  \node[blk, minimum width=1.5cm] (up) at (8.2,0.5) {gate / up};
  \node[blk, minimum width=0.9cm] (down) at (10.3,0.5) {$W_{\rm down}$};
  \node[mask] (mm) at (9.3,0.5) {$\mathbf{M}$};
  \node (in) at (-0.6,-1.2) {$h_\ell$};
  \node[add] (a1) at (6.1,-1.2) {$+$};
  \node[add] (a2) at (12.1,-1.2) {$+$};
  \node[mask] (rm) at (13.1,-1.2) {$\mathbf{R}$};
  \node (out) at (14.3,-1.2) {$h_{\ell+1}$};
  \draw[->] (in) -- (a1);
  \draw[->] (a1) -- node[below, font=\scriptsize] {$u_\ell$} (a2);
  \draw[->] (a2) -- (rm);
  \draw[->] (rm) -- (out);
  \draw[->] (0.6,-1.2) |- (heads.west);
  \draw[->] (heads) -- (hm);
  \draw[->] (hm) -- (wo);
  \draw[->] (wo.east) -| (a1.north);
  \draw[->] (6.6,-1.2) |- (up.west);
  \draw[->] (up) -- (mm);
  \draw[->] (mm) -- (down);
  \draw[->] (down.east) -| (a2.north);
  \node[font=\scriptsize, text=black!60] at (7.1,-1.65) {residual stream};
\end{tikzpicture}}
\caption{Intervention sites in a decoder layer. $\mathbf{H}$ masks complete output-head vectors
before the attention output projection, $\mathbf{M}$ masks MLP channels before the down
projection, and $\mathbf{R}$ masks coordinates of the full layer output, including carried
information. For \texttt{Qwen3.5}, the $\mathrm{H}$ mask follows each layer's attention type.}
\label{fig:hooks}
\end{figure}
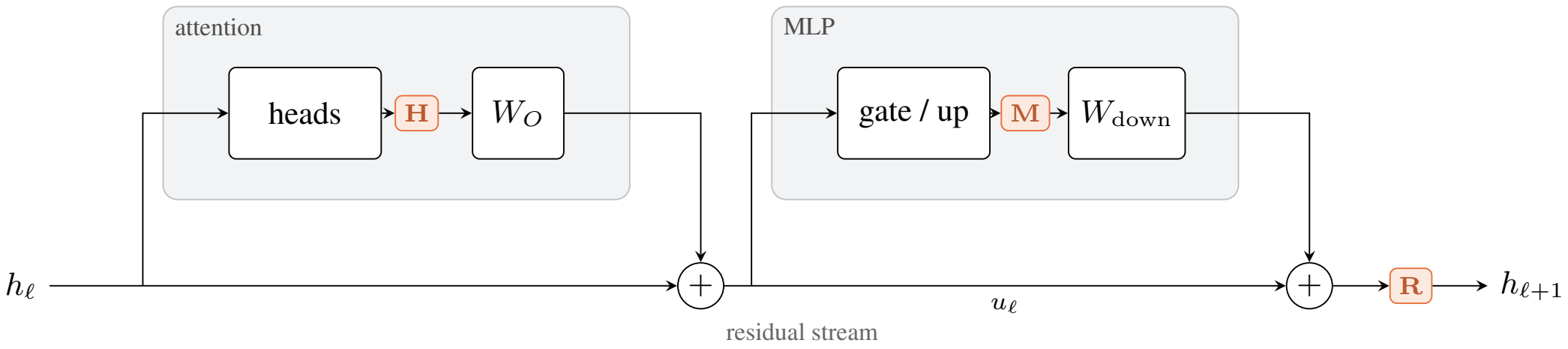
For the hybrid \texttt{Qwen3.5} backbone, whose 24 layers repeat three
linear-attention layers and one full-attention layer, the $\mathbf{H}$ mask follows
each layer's own output-head layout.

\section{Training Protocol Details}
\label{app:setup}
\begin{table}[t]
\centering\small\setlength{\tabcolsep}{3pt}
\caption{Text-backbone dimensions and training hot-pool sizes.
MLP and residual entries are width followed by $\lfloor0.02d\rfloor$ selected units.
For hybrid models, full/linear attention have distinct output-head counts.}
\label{tab:architectures}
\begin{tabular}{lrrrr}
\toprule
Model & Layers & MLP width / hot & Residual width / hot & Heads / hot\\
\midrule
\texttt{Qwen3-0.6B} & 28 & 3072 / 61 & 1024 / 20 & 16 / 2\\
\texttt{Qwen3-1.7B} & 28 & 6144 / 122 & 2048 / 40 & 16 / 2\\
\texttt{Qwen3.5-0.8B} & 24 & 3584 / 71 & 1024 / 20 & 8 / 1; 16 / 2\\
\texttt{Qwen3.5-2B} & 24 & 6144 / 122 & 2048 / 40 & 8 / 1; 16 / 2\\
\texttt{Qwen3-4B} & 36 & 9728 / 194 & 2560 / 51 & 32 / 4\\
\bottomrule
\end{tabular}
\end{table}

\begin{table}[t]
\centering\small\setlength{\tabcolsep}{4pt}
\caption{Training protocol. Budgets and batches are matched
between SFT and \textsc{PathBalance} within a model/dataset comparison.
GSM8K generation budgets differ across model families and are not pooled
as a single identical-budget cross-family experiment.}
\label{tab:training_protocol}
\begin{tabular}{lrrr}
\toprule
Setting & GSM8K & Intermediate Algebra & Precalculus\\
\midrule
Train / validation / test & 6725 / 748 / 1319 & 1165 / 130 / 903 & 671 / 75 / 546\\
Maximum train sequence & 768 & 2816 & 2816\\
Maximum evaluation prompt & 256 & 1024 & 1024\\
New tokens: \texttt{Qwen3} & 1024 & 4096 & 4096\\
New tokens: \texttt{Qwen3.5} & 1536 & 4096 & 4096\\
vLLM context: \texttt{Qwen3} & 1536 & 5120 & 5120\\
vLLM context: \texttt{Qwen3.5} & 2048 & 5120 & 5120\\
Microbatch $\times$ accumulation & $16\times2$ & $4\times2$ & $4\times2$\\
Optimizer steps per epoch & 211 & 146 & 84\\
Maximum epochs & 50 & 25 & 25\\
Validation / logging interval (steps) & 60 / 30 & 60 / 30 & 60 / 30\\
Patience (validation checks) & 10 & 10 & 10\\
Validation / test batch & 8 / 8 & 8 / 8 & 8 / 8\\
\bottomrule
\end{tabular}
\end{table}

\subsection{Optimization and Selection}
Both SFT and \textsc{PathBalance} use AdamW, learning rate $2\times10^{-5}$,
weight decay 0.01, gradient-norm cap 1.0, linear scheduling with 3\% warmup,
and seed 1333. The schedule horizon is the configured maximum training
length, not the eventual early-stop step. The implementation loads BF16
parameters and uses the same optimizer/precision policy in both conditions;
it does not introduce FP32 master weights. Gradient checkpointing is
non-reentrant. Dynamic padding uses the longest sequence in a microbatch,
rounded to a multiple of eight. Effective batches are 32 for GSM8K and 8
for MATH, with a possible smaller last accumulation window.

Generated validation accuracy is evaluated after every 60 optimizer steps.
The best checkpoint changes only when the new accuracy is \emph{strictly}
higher; ties consume patience. Training stops after ten checks without
improvement, not ten epochs. A final partial interval can be evaluated at
the configured end of training. Resumable state is saved at validation
checkpoints; interrupted runs resume from the latest committed state, which
need not be the best checkpoint. Test generation loads the best checkpoint.

\subsection{Unmasked Generation and Scoring}
\label{app:scoring}
Validation and test both use greedy vLLM generation \citep{kwon2023vllm},
with identical prompt construction and scoring within each dataset. Training
hooks and masks are absent. On large-memory GPUs the trainer and persistent
vLLM worker coexist on one GPU without CPU offloading; the 40-GB deployment
uses separate training and generation GPUs. Wall-clock times are therefore not
directly comparable across hardware.

For GSM8K, the fixed rule extracts a number after the last \texttt{\#\#\#\#},
otherwise from the last valid box, otherwise the last numeric substring.
Decimal-normalized equality determines correctness. This fallback can credit
an answer in unfinished reasoning; termination and truncation are therefore
reported separately. For MATH, the final outer \texttt{\textbackslash boxed}
or \texttt{\textbackslash fbox} answer is compared with the gold final box
using \texttt{math-verify} \citep{huggingface2025mathverify}. Missing or
unparseable predictions count as wrong. There is no last-number fallback
for symbolic MATH answers. A failure to parse the gold target aborts scoring
rather than silently reducing accuracy. Exact prompt text and scorer
identifiers appear in Appendix~\ref{app:protocol}.

\paragraph{Reporting scope.}
All settings are reported individually. Checkpoint selection is validation-only. We do not present the maximum over
many settings as an unbiased estimate of a separately selected algorithm.
Paired test-example uncertainty is conditional on one training seed and cannot
establish run-to-run robustness.

\section{Additional Results}
\label{app:results}
\subsection{Training Dynamics}
In several settings, \textsc{PathBalance} reaches its best validation accuracy
at an early check; for example, on GSM8K the \texttt{Qwen3-0.6B} $\mathrm{M}$
checkpoint is selected at step 60, while SFT selects step 720. Selected steps
vary across models and settings, so an early peak is not universal. The
ten-check patience rule permits 600 further optimizer steps without
improvement. The validation records support a higher best-achieved score in
many settings, not a claim of uniformly slower overfitting.

\subsection{Accuracy, Termination, and Answer Format}
The response audit in Appendix~\ref{app:output_audit} separates correctness
from token-cap hits, missing extracted answers, and repeated text.
Table~\ref{tab:behavior} shows that termination is not uniformly improved
by the method. On \texttt{Qwen3-0.6B} Precalculus, cap hits fall from
190/546 to 53/546 under $\mathrm{M}$, accompanying improved accuracy.
On \texttt{Qwen3.5-2B} Precalculus, they instead rise from 133/546 to
303/546, while the $\mathrm{M}$ accuracy gain is small. On 4B Intermediate
Algebra, cap hits change little (140/903 to 150/903) even though accuracy improves
substantially. A single explanation based only on fewer truncated outputs
therefore cannot account for the results.

A missing box is distinct from a mathematically wrong but well-formed answer;
a token-cap hit is distinct from repetition; and a fluent mathematical error
is not by itself evidence of confident hallucination. We retain these
categories rather than merging all errors into one mechanism. We do not
infer improved calibration or hallucination reduction from answer accuracy.

\subsection{Computational Cost}
\label{app:cost}
The method adds a clean forward/backward measurement of each accumulation
window before the masked forward/backward used for optimization. It therefore
does not have the cost profile of ordinary one-pass dropout. Load statistics
are reduced to per-layer vectors rather than writing all per-token activations
to disk, and the graphs are consumed sequentially rather than retaining two
full graphs together. Nevertheless, an extra backward pass is a material
training cost. There is no intervention overhead at inference.

Table~\ref{tab:efficiency} reports measured optimizer-window and validation
times for paired GSM8K runs. Rounded median training costs change from
0.6 to 1.4 seconds for \texttt{Qwen3-0.6B}, from 1.0 to 2.0 seconds for
\texttt{Qwen3-1.7B}, from 0.7 to 1.4 seconds for \texttt{Qwen3.5-0.8B},
and from 1.0 to 2.2 seconds for \texttt{Qwen3.5-2B}. These are observed
step costs, not end-to-end speedup claims: total runtime also depends on
selected/stopping steps, validation generation, export, and hardware placement.

\section{Extended Discussion}
\label{app:discussion}
\paragraph{Two contributions, with different evidence.}
The diagnostic contribution identifies nonuniform load, component-specific
fragility, and selective rescue in fixed models. The training contribution
tests an adaptive intervention motivated by those findings. Its success does
not require claiming that every hot unit is harmful, and its remaining
mechanistic uncertainty does not erase the diagnostic evidence.
Conversely, inference-time fragility does not by itself validate
every training control.

\paragraph{Specialization versus dependence.}
The fact that suppressing useful hot units at inference is harmful is
compatible with temporarily masking them during training: the latter supplies
gold supervision and allows parameters to adapt. Neither experiment implies
that healthy computation must be uniform.

\paragraph{Scope of the evidence.}
The fixed-checkpoint probes measure how sensitive a model is to its hot units;
they do not by themselves show that the growth of concentration caused the later
decline, and repeated sample/checkpoint units are not independent replications.
Attribution load depends on the chosen coordinates and loss, and our results refer
to greedy, non-thinking generation with the scoring rules of
Appendix~\ref{app:protocol}.

\paragraph{Hardware.}
Runs used different GPU types with fixed effective batch sizes; kernel
differences may slightly change numerical trajectories.

\section{Reproducibility and Exact Protocol}
\label{app:protocol}
\subsection{Model and Dataset Identity}
All training runs use full fine-tuning, seed 1333, and thinking disabled.
The five models are loaded from their Hugging Face checkpoints:
\begin{itemize}
\item \texttt{Qwen3-0.6B}: \url{https://huggingface.co/Qwen/Qwen3-0.6B}
\item \texttt{Qwen3-1.7B}: \url{https://huggingface.co/Qwen/Qwen3-1.7B}
\item \texttt{Qwen3-4B}: \url{https://huggingface.co/Qwen/Qwen3-4B-Instruct-2507}
\item \texttt{Qwen3.5-0.8B}: \url{https://huggingface.co/Qwen/Qwen3.5-0.8B}
\item \texttt{Qwen3.5-2B}: \url{https://huggingface.co/Qwen/Qwen3.5-2B}
\end{itemize}

GSM8K is loaded from \texttt{openai/gsm8k}, subset \texttt{main}, default revision.
MATH is loaded from \texttt{DigitalLearningGmbH/MATH-lighteval}, revision
\texttt{0530c78699ea5e8eb5530600900e1f328b48acad}, filtered by subject.
Validation uses 10\% of the official training split with seed 42, not part
of the official test split.

\subsection{Prompts and Token Accounting}
Both training and evaluation use the same system prompt within each dataset.
The user's message is the dataset question, including its supplied mathematical
notation; no options are removed. The assistant target is the full supplied
solution. Disabling the model's dedicated thinking mode does not remove the
step-by-step reasoning explicitly requested by these prompts.
\paragraph{GSM8K system prompt.}
\begin{quote}
You are a mathematics expert. Solve the problem step by step, showing clear
reasoning, and put your final answer after \texttt{\#\#\#\#}.
\end{quote}
\paragraph{MATH system prompt.}
\begin{quote}
You are a mathematics expert. Solve the problem step by step, showing clear
reasoning, and put your final answer within \texttt{\textbackslash boxed\{\}}.
\end{quote}
Training constructs the complete chat-template sequence and verifies that
its prompt prefix equals the generation prompt. Exactly this prefix is
masked from CE. The supervision includes reasoning, final answer, and the
template's completion suffix. No extraction-success filter excludes examples
from training. Prompt caps include the system message and template overhead.
Generation budgets count new tokens only; vLLM context covers prompt plus
generation. Overlength gold or prompt inputs trigger an error rather than
silently changing the task. Dynamic padding concerns training tensors; vLLM
schedules variable-length generation requests without right-padding all
prompts to the maximum configured context.

\subsection{Scoring and Failure Handling}
The GSM8K scorer is \texttt{gsm8k\_hash\_boxed\_last\_numeric\_v3}.
Its prediction precedence is the last hash-answer region, then the final
valid box, then the final signed numeric substring. Commas are normalized,
and decimal equality is used. The gold answer must have a valid final
hash-marked number. This is an answer-extraction convention, not a proof
that the generated reasoning is valid.

The MATH scorer is \texttt{final\_boxed\_v3}. It reads the last outer
box while respecting nested braces. A malformed final box is not replaced
with an earlier correct-looking box. A bare mention of the box command
before a later valid box does not prevent the latter from being read.
Symbolic equivalence is checked with \texttt{math-verify}; an empty,
unparseable, or timed-out prediction is wrong. Invalid gold parsing is a
hard error. Gold sentence punctuation has a narrow cleanup fallback that
is not applied to arbitrary malformed predictions. The same scorer is used
for validation and test.

\subsection{Training-State Semantics}
The Hugging Face trainer owns optimizer stepping, scheduling, callbacks,
evaluation intervals, and checkpoint state. Its customization adds the clean
measurement pass and masked CE, preserves full-window token normalization,
and restores data/RNG/callback state on resume. The clean measurement's
parameter gradients are discarded before the masked pass. The same masks
remain active through backward recomputation, then are removed before
validation. Parameter counts in the included metadata confirm that all
model parameters are trainable, and saved checkpoints contain the full model.

Every validation checkpoint saves the latest resumable state; best-model
selection is a separate strictly improving accuracy record. A tie does not
reset patience. The final test explicitly loads that selected checkpoint.

\subsection{Result Collection}
\label{app:provenance}
The main results comprise 105 runs (five models, three datasets, and seven
settings including SFT), all with full fine-tuning on the full datasets. All
tables are generated from the saved per-example test results.

\section{Diagnostic Protocol}
\label{app:diagnostic_protocol}
The diagnostic run fine-tunes \texttt{Qwen3-4B} for 15 epochs
with full fine-tuning, using a microbatch of two and accumulation of four. It saves
a checkpoint after every epoch and measured per-sample activation/gradient information; this
diagnostic logger averages load within each sample before averaging across
samples, and its position mask is offset by one token from the training-time
measurement of Section~\ref{sec:method_rule}.
Precalculus uses best epoch 4 and final epoch 15 in the paired MLP probes;
Intermediate Algebra uses best epoch 1 and epoch 8, with all 15 checkpoints
available for trajectory analysis. These per-epoch checkpoints are distinct from the
60-step validation checks of Section~\ref{sec:training_setup}. The causal generation probes use a 2048-token cap; the residual probe
uses 3072 and reproduces the same baseline (134/410).

\paragraph{Aggregation units.}
The per-example top-mass values (Table~\ref{tab:diagnostics}a and
Figure~\ref{fig:teaser}, panel~1) and the sample-conditional retention analysis
use different aggregation units.
They should not be collapsed into a single numerical effect size. A low
MLP retention association in one analysis and a strong MLP intervention in
another are not logically contradictory: one predicts natural transitions,
whereas the other perturbs a fixed model.

The diagnostic head probes target 3/32 heads (9.375\%), unlike the 12.5\% head
pool used in training. The rounded 195-neuron diagnostic MLP intervention also differs by one neuron
from the floor-rounded 194-neuron 4B training intervention.
Same-count random controls in the diagnostic probes are therefore interpreted
within their respective experiment, not reused as training-dropout controls.

\paragraph{Exposure and statistical units.}
Train-defined hot sets and sample-level exposure are distinct from ranking
the responses themselves into high/low exposure groups. An example can
have high exposure in some layers and low exposure in others; an averaged
exposure statistic does not assert that every layer follows the same route.
The 410 MLP, 84 head, and 90 rescue units include sample/checkpoint pairs.
Reported significance should be read with that repeated-measure
structure and exploratory layer selection in mind. Confidence- or
difficulty-adjusted transition analyses are not established by restricting
to currently correct examples alone.

\section{Paired Uncertainty for Training Results}
\label{app:statistics}
For each $\mathrm{M}$ comparison, align test examples by identifier
and count SFT-wrong/PB-correct rescues $b$ and SFT-correct/PB-wrong harms
$c$. The paired effect is $100(b-c)/n$ percentage points. The exact
two-sided discordant-pair test uses a binomial null with probability one
half conditional on $b+c$. Percentile intervals resample test examples
20,000 times, with a fixed analysis seed, retaining pairing. This is
equivalent to multinomial resampling of rescued, harmed, and unchanged
outcomes. It does not resample training runs or correct for exploratory
configuration selection. All reported $p$ values are unadjusted.
\begin{table}[p]
\centering\footnotesize
\setlength{\tabcolsep}{3pt}
\caption{Paired comparison of the $\mathrm{M}$ setting against SFT. Intervals are percentile paired example-bootstrap intervals (20,000 replicates), conditional on these trained checkpoints, not training-seed uncertainty. Exact discordant-pair tests are unadjusted and descriptive.}
\label{tab:paired}
\begin{tabular}{llrrrr}
\toprule
Model & Dataset & Rescued & Harmed & $\Delta$ [95\% CI] & $p$ \\
\midrule
\texttt{Q3-0.6B} & GSM8K & 320 & 117 & +15.39 [12.36, 18.35] & $<10^{-4}$ \\
\texttt{Q3-0.6B} & Int. Alg. & 224 & 28 & +21.71 [18.60, 24.92] & $<10^{-4}$ \\
\texttt{Q3-0.6B} & Precalc. & 123 & 18 & +19.23 [15.20, 23.26] & $<10^{-4}$ \\
\texttt{Q3-1.7B} & GSM8K & 118 & 95 & +1.74 [-0.45, 3.94] & 0.1315 \\
\texttt{Q3-1.7B} & Int. Alg. & 367 & 14 & +39.09 [35.66, 42.52] & $<10^{-4}$ \\
\texttt{Q3-1.7B} & Precalc. & 203 & 19 & +33.70 [29.12, 38.28] & $<10^{-4}$ \\
\texttt{Q3.5-0.8B} & GSM8K & 293 & 166 & +9.63 [6.44, 12.81] & $<10^{-4}$ \\
\texttt{Q3.5-0.8B} & Int. Alg. & 84 & 47 & +4.10 [1.66, 6.64] & 0.0016 \\
\texttt{Q3.5-0.8B} & Precalc. & 49 & 34 & +2.75 [-0.55, 6.04] & 0.1239 \\
\texttt{Q3.5-2B} & GSM8K & 283 & 95 & +14.25 [11.52, 16.98] & $<10^{-4}$ \\
\texttt{Q3.5-2B} & Int. Alg. & 190 & 52 & +15.28 [12.07, 18.60] & $<10^{-4}$ \\
\texttt{Q3.5-2B} & Precalc. & 51 & 44 & +1.28 [-2.20, 4.76] & 0.5384 \\
\texttt{Q3-4B} & GSM8K & 28 & 19 & +0.68 [-0.30, 1.67] & 0.2430 \\
\texttt{Q3-4B} & Int. Alg. & 467 & 14 & +50.17 [46.73, 53.60] & $<10^{-4}$ \\
\texttt{Q3-4B} & Precalc. & 283 & 14 & +49.27 [44.69, 53.85] & $<10^{-4}$ \\
\bottomrule
\end{tabular}
\end{table}

\section{Output and Efficiency Audits}
\label{app:output_audit}
Token-cap hits use vLLM's recorded \texttt{finish\_reason=length}; missing
extraction means the saved prediction field is empty, not every symbolic
verification failure. Repetition is
$1-|\mathrm{unique\ whitespace\ 4grams}|/|\mathrm{whitespace\ 4grams}|$,
defined as zero for fewer than four words and then averaged over outputs.
\begin{table}[p]
\centering\footnotesize
\setlength{\tabcolsep}{3pt}
\caption{Output behavior of matched SFT and $\mathrm{M}$ models. Each cell gives SFT / $\mathrm{M}$. Truncation and missing extracted answers are counts, and repetition is the mean repeated whitespace 4-gram fraction. Missing extraction does not include all verifier failures. These descriptive metrics do not establish hallucination.}
\label{tab:behavior}
\begin{tabular}{llrrrr}
\toprule
Model & Dataset ($n$) & Truncated & No answer & Repetition & Mean tokens \\
\midrule
\texttt{Q3-0.6B} & GSM8K (1319) & 29 / 7 & 1 / 0 & 0.06 / 0.05 & 145 / 240 \\
\texttt{Q3-0.6B} & Int. Alg. (903) & 165 / 103 & 190 / 99 & 0.22 / 0.23 & 990 / 1361 \\
\texttt{Q3-0.6B} & Precalc. (546) & 190 / 53 & 201 / 53 & 0.38 / 0.22 & 1567 / 1156 \\
\texttt{Q3-1.7B} & GSM8K (1319) & 9 / 1 & 0 / 0 & 0.07 / 0.04 & 273 / 265 \\
\texttt{Q3-1.7B} & Int. Alg. (903) & 150 / 92 & 158 / 92 & 0.20 / 0.20 & 969 / 1423 \\
\texttt{Q3-1.7B} & Precalc. (546) & 42 / 42 & 53 / 41 & 0.14 / 0.17 & 677 / 1204 \\
\texttt{Q3.5-0.8B} & GSM8K (1319) & 0 / 69 & 0 / 0 & 0.02 / 0.07 & 123 / 385 \\
\texttt{Q3.5-0.8B} & Int. Alg. (903) & 26 / 413 & 42 / 417 & 0.09 / 0.28 & 434 / 2269 \\
\texttt{Q3.5-0.8B} & Precalc. (546) & 35 / 131 & 65 / 154 & 0.14 / 0.27 & 601 / 1313 \\
\texttt{Q3.5-2B} & GSM8K (1319) & 17 / 54 & 0 / 0 & 0.05 / 0.06 & 142 / 412 \\
\texttt{Q3.5-2B} & Int. Alg. (903) & 204 / 497 & 210 / 494 & 0.24 / 0.18 & 1134 / 2771 \\
\texttt{Q3.5-2B} & Precalc. (546) & 133 / 303 & 125 / 302 & 0.26 / 0.38 & 1249 / 2526 \\
\texttt{Q3-4B} & GSM8K (1319) & 29 / 21 & 0 / 0 & 0.04 / 0.03 & 294 / 265 \\
\texttt{Q3-4B} & Int. Alg. (903) & 140 / 150 & 154 / 130 & 0.17 / 0.13 & 894 / 1807 \\
\texttt{Q3-4B} & Precalc. (546) & 44 / 70 & 50 / 60 & 0.14 / 0.11 & 659 / 1583 \\
\bottomrule
\end{tabular}
\end{table}

\begin{table}[p]
\centering\footnotesize
\setlength{\tabcolsep}{3pt}
\caption{Measured GSM8K optimizer-window cost for SFT / $\mathrm{M}$. Median seconds include the clean measurement pass where present and exclude validation; validation is reported separately. Peak allocated memory is from the trainer process, not total device use including vLLM. These paired runs used the same H100 deployment type; timings are descriptive, not a controlled hardware benchmark.}
\label{tab:efficiency}
\begin{tabular}{lrrr}
\toprule
Model & Train seconds/update & Seconds/validation & Peak allocated GiB \\
\midrule
\texttt{Q3-0.6B} & 0.6 / 1.4 & 66.7 / 69.1 & 21.0 / 22.5 \\
\texttt{Q3-1.7B} & 1.0 / 2.0 & 62.8 / 90.8 & 29.9 / 32.9 \\
\texttt{Q3.5-0.8B} & 0.7 / 1.4 & 47.3 / 43.0 & 32.2 / 33.7 \\
\texttt{Q3.5-2B} & 1.0 / 2.2 & 72.5 / 70.0 & 41.1 / 43.6 \\
\bottomrule
\end{tabular}
\end{table}

\subsection{Illustrative Failure and Rescue Cases}
These two examples are the first sample IDs, in each subject, for which the
\texttt{Qwen3-0.6B} SFT output is wrong and truncated while the $\mathrm{M}$
output is correct. They illustrate a failure mode, not its frequency.

\paragraph{Intermediate Algebra, sample 7.}
For the minimum distance from the origin to
$x^2+8xy+7y^2=225$, the gold answer is $5$. SFT consumes 4096 tokens
and repeatedly applies AM--GM with escalating exponents, including powers
6291456 and 12582912, without finishing. The $\mathrm{M}$ model finishes
in 1374 tokens; its final calculation uses
$(x,y)=(\sqrt{5},2\sqrt{5})$ and returns $\boxed{5}$.

\paragraph{Precalculus, sample 12.}
For spherical coordinates $(12,2\pi/3,\pi/4)$, the target is
$x+z=3\sqrt{2}$. SFT reaches 4096 tokens while repeating
$\rho\cos\theta\sin\phi+\rho\cos\phi$ without a final answer.
The $\mathrm{M}$ model finishes in 569 tokens, computes
$x=-3\sqrt{2}$ and $z=6\sqrt{2}$, and returns $\boxed{3\sqrt{2}}$.
Neither example demonstrates where alternative computation was learned;
the aggregate audit also contains settings in which truncation increases.

\clearpage
\clearpage

\end{document}